\documentclass[sigconf,nonacm]{acmart}

\usepackage{booktabs}
\usepackage{amssymb}   
\usepackage{tikz}
\usetikzlibrary{arrows.meta,positioning}
\usepackage{pifont}   
\graphicspath{{figs/}{./}}

\copyrightyear{2026}
\acmYear{2026}

\tikzset{
  cbox/.style={draw, rounded corners, align=center, inner sep=3pt, font=\scriptsize,
               minimum height=10mm, text width=23mm},
  strong/.style={cbox, fill=green!12},
  weakb/.style={cbox, fill=orange!12},
  failb/.style={cbox, fill=red!10},
  ceilb/.style={cbox, dashed, fill=black!6},
  arr/.style={-{Latex[length=2mm]}, thick},
}

\begin{document}

\title[When the Population Prior Is the Ceiling]{When the Population Prior Is the
Ceiling: On the Recoverability of Individual Affective Differences in EEG--fNIRS
Continuous Emotion Regression under Small-Cohort Data}

\author{Jiaxi Yuan}
\affiliation{%
  \institution{Universit\'e Paris Cit\'e \& Sorbonne Universit\'e}
  \city{Paris}
  \country{France}}
\email{jiaxi.yuan@etu.u-paris.fr}

\author{Mingyu Li}
\affiliation{%
  \institution{Universit\'e Paris Cit\'e \& Sorbonne Universit\'e}
  \city{Paris}
  \country{France}}
\email{mingyu.li@etu.u-paris.fr}

\author{Wenjin Qin}
\affiliation{%
  \institution{Beijing Normal University}
  \city{Beijing}
  \country{China}}
\email{202421061111@mail.bnu.edu.cn}

\author{Licong Liu}
\affiliation{%
  \institution{Virginia Polytechnic Institute and State University}
  \city{Blacksburg}
  \country{USA}}
\email{licongl25@vt.edu}

\renewcommand{\shortauthors}{Yuan et al.}

\begin{abstract}
We study continuous valence--arousal regression from synchronized EEG and fNIRS,
under an evaluation protocol that pairs a fixed set of stimulus videos with
\emph{new} subjects. This shared-stimulus setting makes a \emph{population
stimulus prior}---the per-video, per-second average reaction of the training
cohort---an admissible and, we find, near-optimal predictor. We adopt a simple
decomposition of the per-second label into a stimulus-shared component, a
subject-specific component, and within-subject noise, and validate it empirically:
a variance decomposition attributes $71\%$/$46\%$ of valence/arousal label
variance to the shared stimulus (inter-subject correlation $0.84$/$0.67$), while
the \emph{systematic} individual part is only $7$--$9\%$. We then ask whether the
neural signal can recover that individual part. Framed as a ladder of increasingly
expressive hypotheses---per-second residual, per-subject offset, per-subject
affine calibration, and a deep multimodal graph--temporal model---none recovers it
under leave-one-subject-out (LOSO) evaluation, and for arousal neural prediction is
\emph{anti-predictive}; against an oracle upper bound the recovered fraction is
essentially zero. A learning curve over cohort size ($N{=}8\rightarrow23$) shows
the failure does not diminish as subjects are added. Under this protocol and cohort
size we observe evidence consistent with an \emph{apparent information} limit---the
calibration does not appear in the cross-subject-generalizable features we
extract---rather than a mere shortage of data or model capacity, and we discuss the
implications for evaluation and model design.
\end{abstract}



\maketitle

\begin{figure*}[t]
\centering
\begin{tikzpicture}[node distance=5mm and 7mm]
\node[cbox] (stim) {Shared stimulus\\\emph{same videos,\\new subjects}};
\node[strong, right=of stim] (prior) {Population prior $\mu_{v,t}$\\\emph{71\%/46\% var.\\ISC .84/.67}};
\node[weakb, right=of prior] (res) {Individual residual $\delta$\\\emph{only 7--9\%\\systematic}};
\node[failb, right=of res] (ladder) {Recoverability ladder\\H1 resid.\;$\to$\;H2 offset\\$\to$\;H3 affine\;$\to$\;H4 deep};
\node[ceilb, right=of ladder] (oracle) {Oracle ceiling\\$+3.0$ MAE\\\emph{unrecovered}};
\draw[arr] (stim)--(prior);
\draw[arr] (prior)--(res);
\draw[arr] (res)--(ladder);
\draw[arr] (ladder)--(oracle);
\node[below=1mm of ladder, red!70!black, font=\scriptsize\itshape] {all fail ($\alpha^{*}{=}0$)};
\end{tikzpicture}
\caption{The paper's logic in one line. A strong stimulus prior explains most of
the label; only a small \emph{systematic} individual residual remains; a ladder of
increasingly expressive neural predictors fails to recover it, leaving a large
oracle ceiling unreached. Numbers are from \S\ref{sec:results}.}
\label{fig:concept}
\end{figure*}
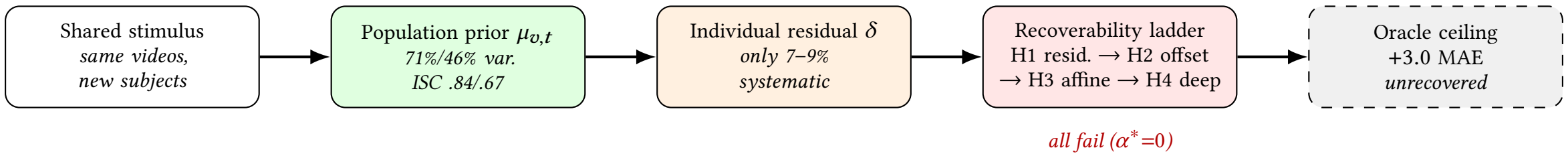

\section{Introduction}
Physiological-signal emotion recognition aims to estimate affect---often as
continuous valence and arousal, the axes of the circumplex model
\cite{russell1980circumplex,bradley1994sam}---from signals such as EEG and fNIRS
\cite{picard1997affective,eegmm2025survey}. We study the MER-PS setting
\cite{lian2026mer}: per-second valence--arousal regression on a $[1,255]$ scale
from EEG (64 channels at 200\,Hz) and fNIRS (51 channels at 47.62\,Hz), scored by
mean absolute error (MAE), $\text{Overall}=(\text{MAE}_{\text{val}}+
\text{MAE}_{\text{aro}})/2$.

The field has largely pursued ever more expressive subject-general models, tacitly
assuming the neural signal carries the information needed to explain
\emph{individual} differences in affect---an assumption rarely tested directly. We
test it. To do so we take a property of the protocol seriously: evaluation reuses
the \emph{same} stimulus videos as training with \emph{new} subjects. Because
emotional responses to a shared stimulus are strongly correlated across people
\cite{hasson2004isc,nummenmaa2012sync}, the per-video, per-second population
average---a \emph{stimulus prior}---is a strong, admissible baseline that a neural
model must beat to show it has learned something individual. Controlling for such
non-neural baselines is what separates measured from apparent progress
\cite{sculley2018winners}. We adopt a \emph{recoverability-first} stance
(Fig.~\ref{fig:concept}): quantify what the prior explains, then ask---against an
oracle bound---whether the neural signal recovers the individual remainder.

\smallskip\noindent\textbf{Contributions.}
(i) an empirically validated label decomposition showing the systematic individual
component is small but nonzero (\S\ref{sec:results}); (ii) an oracle skyline
localizing that component to a scale-dominated per-subject affine calibration
($+3.0$ MAE); (iii) a ladder of recoverability tests---residual, offset, affine,
deep---none of which recovers it under LOSO ($N{=}24$), arousal being
anti-predictive; and (iv) a learning curve indicating that, in this regime, the
failure is not explained by cohort size.

\section{Related Work}
\label{sec:related}
\textbf{Population / stimulus modeling.} Emotional responses to shared stimuli are
strongly synchronized across people \cite{hasson2004isc,nummenmaa2012sync}, and
population averages are used as templates or priors; strong non-neural baselines are
a known prerequisite for credible claims \cite{sculley2018winners}. \textbf{Subject
adaptation.} Cross-subject non-stationarity is the central obstacle in
physiological decoding, addressed by transfer learning and domain adaptation
\cite{jayaram2016transfer,lotte2018review,ganin2015dann,crosssubj2023review,
crosssubj2025contrastive}, whose benefit is bounded by inter-subject divergence
\cite{bendavid2010theory} and is uncertain at small $n$ \cite{varoquaux2018cv}.
\textbf{Multimodal fusion.} EEG and fNIRS are complementary and increasingly fused
with graph and attention architectures \cite{fazli2012hybrid,song2020dgcnn,
zhong2022rgnn,eegfnirs2024gcn,eegmm2025survey}. Across these threads, models are
compared on aggregate error; \emph{no prior work asks} how much of that error a
stimulus prior already explains, nor whether the neural signal can recover the
individual component the prior leaves behind. That question is our subject.

\section{Problem Formulation}
\label{sec:theory}
Let $y_{i,v,t}\in[1,255]$ be subject $i$'s rating for video $v$ at second $t$ (for a
fixed affective dimension). We \emph{adopt} the decomposition
\begin{equation}
y_{i,v,t} \;=\; \underbrace{\mu_{v,t}}_{\text{stimulus-shared}}
\;+\; \underbrace{\delta_{i,v,t}}_{\text{individual}}
\;+\; \underbrace{\varepsilon_{i,v,t}}_{\text{within-subject noise}},
\label{eq:decomp}
\end{equation}
with $\mu_{v,t}=\mathbb{E}_i[y_{i,v,t}]$, $\delta$ the subject-specific deviation
($\mathbb{E}_i[\delta]=0$), and $\varepsilon$ unstructured noise. Because $\delta$
has zero mean within every $(v,t)$ cell \emph{by construction} ($\sum_i
\delta_{i,v,t}=0$), the stimulus and individual terms are orthogonal, so
Eq.~\eqref{eq:decomp} yields the exact analysis-of-variance identity
\begin{equation}
\mathrm{Var}(y) \;=\; \underbrace{\mathrm{Var}(\mu)}_{\text{stimulus}}
\;+\; \underbrace{\mathrm{Var}(\delta)+\mathrm{Var}(\varepsilon)}_{\text{within-cell}},
\label{eq:anova}
\end{equation}
with the stimulus--individual cross-term vanishing (it is $\mu$ times a within-cell
sum of $\delta$, which is zero); \S\ref{sec:results} estimates these shares
directly. As the metric is MAE, the loss-optimal per-cell constant is the
population median, which robust central estimators approximate while controlling
variance \cite{hastie2009esl}.

\paragraph{Recoverability, defined.}
No function of $\mu$ can explain $\delta$, so \emph{any} predictor that improves on
the prior must infer the individual term $\delta$ from the neural features. We
therefore \emph{operationalize} recoverability as the fraction of the oracle
$\delta$-driven MAE reduction (Eq.~\eqref{eq:affine}) that a neural predictor attains
under LOSO---zero means the features carry no cross-subject-usable information about
the individual response.

\paragraph{An oracle skyline.}
We upper-bound the recoverable part of $\delta$ by the best per-subject \emph{affine}
map, fit on subject $i$'s \emph{own held-out labels}:
\begin{equation}
\hat{y}_{i,v,t} \;=\; a_i + s_i\,\mu_{v,t}.
\label{eq:affine}
\end{equation}
We choose affine deliberately: it is the simplest calibration that jointly captures
a per-subject baseline offset ($a_i$) and a per-subject response dynamic-range scale
($s_i$)---the two ways a subject can systematically differ from the population
trajectory. A richer (nonlinear/higher-order) per-subject map could only \emph{raise}
this ceiling, so Eq.~\eqref{eq:affine} is a conservative skyline. A deployable model
must instead \emph{predict} $(a_i,s_i)$, or $\delta$, from the subject's signal; we
measure how much of the skyline such prediction attains.

\section{Methods}
\subsection{Dataset and evaluation protocol}
We use the public MER-PS trainval set \cite{lian2026mer}: 24 subjects, each viewing
the same 15 emotion-elicitation videos \cite{gross1995emotion} (360 trials), with
synchronized EEG (64 ch, 200\,Hz) and fNIRS (51 ch, 47.62\,Hz) and continuous
valence/arousal at 1\,Hz on a $[1,255]$ scale \cite{bradley1994sam}; video lengths
range $60$--$170$\,s. We evaluate by leave-one-subject-out (LOSO) cross-validation
(24 folds): for each held-out subject the prior and every model are fit only on the
other 23, and per-dimension MAE is measured on the held-out subject. This isolates
$\mu$ from $\delta$. LOSO error bars are wide at this $n$ \cite{varoquaux2018cv}, so
we report directional and monotone effects and variation across cohort subsets.

\subsection{Population prior and physiological features}
For each $(v,t)$ we estimate $\mu$ over training subjects (mean, trimmed mean, or
median), optionally with smoothing, amplitude scaling, or emotion-category shrinkage.
Per second and EEG channel we compute, over five bands
($\delta,\theta,\alpha,\beta,\gamma$), relative band power and differential entropy
\cite{duan2013differential,zheng2015seed} (10 features/channel). fNIRS is band-passed
zero-phase over $0.01$--$0.08$\,Hz to attenuate the Mayer band ($\sim$0.1\,Hz), a
systemic confound \cite{tachtsidis2016fnirs,pinti2020present}; we then take
per-channel band statistics, and mask the four EEG channels most prone to muscle
artifact (T7/T8/FT7/FT8) \cite{muthu2013emg}. Every feature is
\emph{subject-normalized} (within-subject z-score) \cite{jayaram2016transfer}. Ridge
tests use a pooled 44-d per-second vector (channel-wise mean and standard deviation
of EEG and fNIRS features); the deep model keeps full per-channel node features
(13/node EEG, 15/node fNIRS).

\subsection{Deep fusion model}
As a \emph{representative high-capacity nonlinear baseline}---not a claimed
state of the art---we use an adaptive-graph temporal network in the lineage of
graph-convolutional EEG models \cite{song2020dgcnn,zhong2022rgnn,schirrmeister2017deep}.
Per modality, channels are treated as graph nodes whose connectivity is a
\emph{learned adaptive adjacency} (a trainable node--node affinity matrix, rather
than a fixed anatomical graph), enabling data-driven functional links; spatial
mixing uses a Chebyshev spectral graph convolution (order 3, i.e.\ up to 3-hop
neighborhoods), with hidden width 64, 4 attention heads, and dropout 0.5. Two
temporal residual blocks (kernel 3) model within-trial dynamics, and a shared head
regresses valence/arousal. A contrastive term (weight 0.05) aligns the EEG and fNIRS
trial embeddings, regularizing the shared representation. We deliberately use
\emph{no} cross-modal attention/gating: at this cohort size an ablation found it did
not help and increased overfitting, consistent with the small-$n$ regime. Training is
per whole-trial sequence with an $L_1$ objective, AdamW (lr $10^{-3}$, weight decay
$10^{-4}$), batch 4, up to 90 epochs with early stopping (patience 15) on held-out
MAE; the prior may be supplied as an input feature.

\subsection{Recoverability ladder}
Writing $\text{label}=\mu+\delta$, we test hypotheses of increasing structure
(Fig.~\ref{fig:ladder}; the shared procedure is boxed as Algorithm~1).
\textbf{H1 Residual}: predict per-second $\delta$ by ridge
($\lambda\in\{1,10,10^2,10^3\}$) and blend $\mu+\alpha\hat{\delta}$, choosing
$\alpha$ on held-out data. \textbf{H2 Offset}: predict the per-subject constant $a_i$
from a per-subject feature summary (session mean/std). \textbf{H3 Affine}: predict
$(a_i,s_i)$. \textbf{H4 Deep}: the model above. Each is trained under LOSO; the oracle
version gives the ceiling. A \emph{learning curve} ($N\in\{8,12,16,20,23\}$, 12
random cohorts each for $N<23$) then separates cohort size from feature adequacy.

\begin{figure}[t]
\centering
\begin{tikzpicture}[node distance=3.2mm and 5mm]
\node[failb, text width=17mm] (h1) {\textbf{H1}\\per-sec.\\residual};
\node[failb, text width=17mm, right=of h1] (h2) {\textbf{H2}\\$+$offset\\$a_i$};
\node[failb, text width=17mm, right=of h2] (h3) {\textbf{H3}\\$+$scale\\$s_i$};
\node[failb, text width=17mm, right=of h3] (h4) {\textbf{H4}\\deep\\nonlinear};
\draw[arr] (h1)--(h2); \draw[arr] (h2)--(h3); \draw[arr] (h3)--(h4);
\node[ceilb, above=6mm of h2, text width=40mm, xshift=8mm] (orc)
   {\textbf{Oracle affine ceiling} $+3.0$ MAE};
\draw[arr, dashed, gray] (h1.north) to[out=90,in=180] (orc.west);
\node[below=1mm of h1, red!70!black, font=\scriptsize] {$\alpha^{*}{=}0$};
\node[below=1mm of h2, red!70!black, font=\scriptsize] {$-$};
\node[below=1mm of h3, red!70!black, font=\scriptsize] {\ding{55}};
\node[below=1mm of h4, red!70!black, font=\scriptsize] {$\le 0$};
\node[right=5mm of h4, align=left, font=\scriptsize] {increasing\\structure /\\capacity\\$\longrightarrow$};
\end{tikzpicture}
\caption{The recoverability ladder. Increasingly expressive predictors (left to
right) are tested against the oracle ceiling; none recovers the individual
calibration (results in Table~\ref{tab:ladder}). ``\ding{55}'' marks the
catastrophic affine case.}
\label{fig:ladder}
\end{figure}
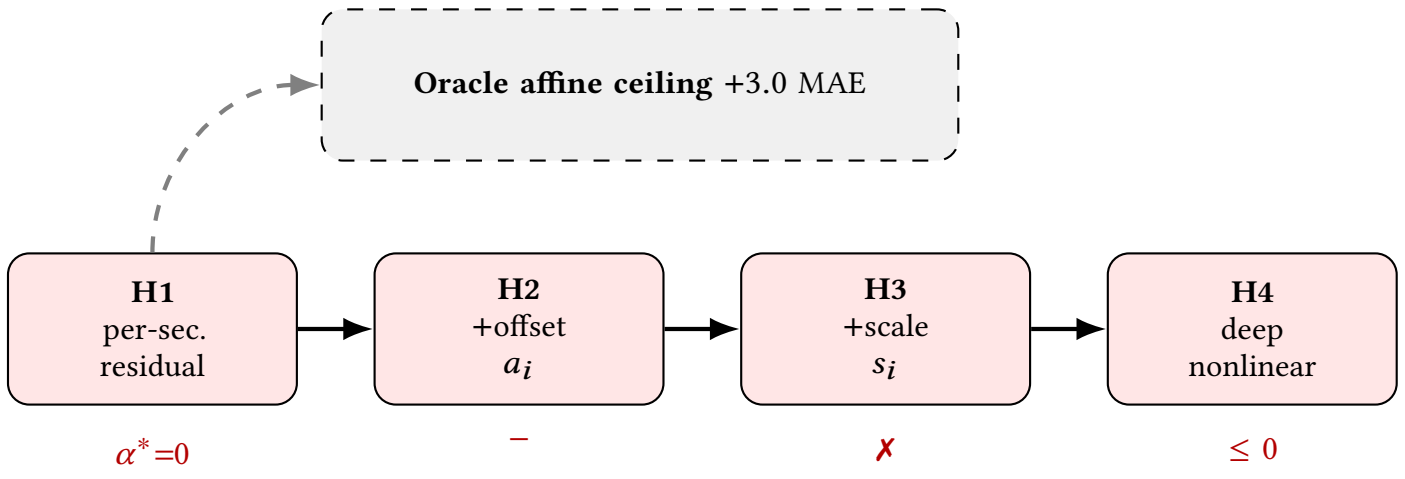

\begin{figure}[t]
\centering
\setlength{\fboxsep}{4pt}
\fbox{\begin{minipage}{0.90\columnwidth}
\footnotesize
\textbf{Algorithm 1}\quad Recoverability test (one LOSO fold, held-out subject $j$)\\[2pt]
\hrule\vspace{3pt}
\textbf{Input:} training subjects $\mathcal{T}$, features $g$, labels $y$\\[1pt]
1.\ \ $\mu \leftarrow$ per-$(v,t)$ central estimate over $\mathcal{T}$ \hfill(prior)\\
2.\ \ $\delta_i \leftarrow y_i-\mu$ for $i\in\mathcal{T}$ \hfill(individual target)\\
3.\ \ fit $f:\,g\mapsto\delta$ \ (or $g\mapsto(a_i,s_i)$) on $\mathcal{T}$ \hfill(H1--H4)\\
4.\ \ $\hat{\delta}_j \leftarrow f(g_j)$;\quad $\hat{y}_j \leftarrow \mu+\alpha\,\hat{\delta}_j$ \hfill(blend)\\
5.\ \ pick $\alpha$ on held-out data; compare $\mathrm{MAE}(\hat{y}_j,y_j)$ to $\mathrm{MAE}(\mu,y_j)$\\[1pt]
\textbf{Output:} recovered $\Delta$MAE \ ($=0$ when $\alpha^{*}{=}0$)
\end{minipage}}
\caption{The recoverability-ladder procedure. Rungs H1--H4 differ only in the
predictor $f$ at step 3; the oracle fits $f$ on the held-out subject's own labels,
upper-bounding what any $f$ trained cross-subject could achieve.}
\label{alg:ladder}
\end{figure}

\section{Results}
\label{sec:results}
\subsection{The label decomposition, empirically}
\begin{figure}[t]
  \centering
  \includegraphics[width=0.84\columnwidth]{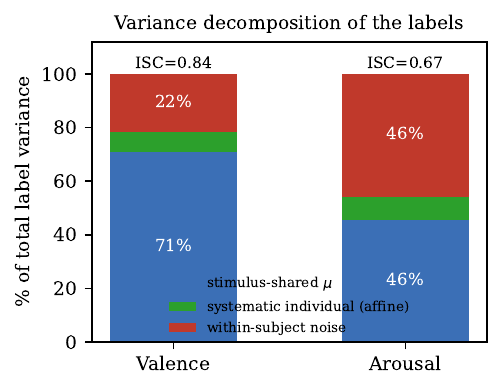}
  \caption{Variance decomposition of the labels. The stimulus explains most of
  valence and about half of arousal variance (ISC $0.84$/$0.67$); the systematic
  individual component is only $7$--$9\%$. \emph{This small, noisy individual term is
  precisely what the recoverability ladder (\S\ref{sec:ladder}) then tries---and
  fails---to predict.}}
  \label{fig:var}
\end{figure}

Figure~\ref{fig:var} decomposes total label variance. The shared stimulus $\mu$
accounts for $70.9\%$ of valence and $45.6\%$ of arousal variance (mean
leave-one-out ISC $0.84$ and $0.67$)---direct evidence of the strong shared response
\cite{hasson2004isc,nummenmaa2012sync}. The \emph{systematic} individual component is
only $7.4\%$/$8.6\%$; the rest ($21.7\%$/$45.8\%$) is unstructured noise. So there is
a systematic individual signal to recover, but it is small and, for arousal, buried
under nearly half the variance.

\subsection{The population prior is near its ceiling}
Table~\ref{tab:loso} sweeps the central estimator under LOSO; the full range spans
only $0.6$ Overall MAE, and smoothing, scaling, and shrinkage each move Overall by
$\leq 0.05$ (omitted). Once $\mu$ is estimated, the prior offers little further
signal.

\begin{table}[t]
\caption{LOSO prior ablation (per-dimension MAE, $[1,255]$ scale). Estimator choice
moves Overall by $<0.6$: the prior is at its own ceiling.}
\label{tab:loso}
\begin{tabular}{lccc}
\toprule
Estimator & MAE$_{\text{val}}$ & MAE$_{\text{aro}}$ & Overall \\
\midrule
mean      & 27.26 & 31.22 & 29.24 \\
trim 0.20 & 26.78 & 30.69 & 28.73 \\
trim 0.30 & 26.69 & 30.66 & 28.67 \\
trim 0.35 & 26.57 & 30.71 & \textbf{28.64} \\
median    & 26.81 & 30.90 & 28.85 \\
\bottomrule
\end{tabular}
\end{table}

\subsection{The recoverability ladder}
\label{sec:ladder}
\begin{figure}[t]
  \centering
  \includegraphics[width=\columnwidth]{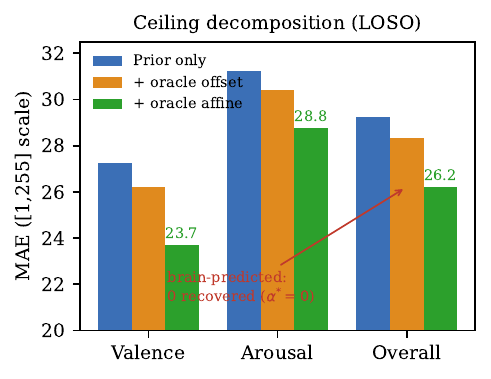}
  \caption{Oracle ceiling decomposition (LOSO). A per-subject \emph{affine}
  calibration recovers $+3.0$ Overall MAE, but the brain-predicted versions recover
  essentially none of it ($\alpha^{*}{=}0$). \emph{The gap between the green bars and
  the prior is what a neural model would need to close.}}
  \label{fig:ceiling}
\end{figure}

An oracle per-subject offset lowers Overall MAE by $0.9$; the oracle affine by $3.0$
(Table~\ref{tab:oracle}, Fig.~\ref{fig:ceiling}). The $2.1$-point gap between the two
confirms that the \emph{dynamic range} of responses ($s_i$), not the baseline bias
($a_i$), dominates the systematic individual differences---closing the loop with the
variance analysis of \S\ref{sec:analysis}. Table~\ref{tab:ladder} reports the
achievable side. H1 residual gives $\alpha^{*}{=}0$; H2 offset is worse than the
prior (arousal anti-predictive); H3 affine is catastrophic; H4 deep does not exceed
the prior. Every rung recovers essentially none of the oracle headroom.

\begin{table}[t]
\caption{Method summary: the recoverability ladder vs.\ the oracle. ``Recovers?''
is the change in Overall MAE relative to the prior; only the oracle (which reads
held-out labels) helps.}
\label{tab:ladder}
\begin{tabular}{llc}
\toprule
Hypothesis & Predicts & Recovers? ($\Delta$Overall) \\
\midrule
H1 residual (ridge)      & per-second $\delta$ & \ding{55}\ \ $+0.00$ ($\alpha^{*}{=}0$) \\
H2 offset                & $a_i$               & \ding{55}\ \ $-0.6$ to $-1.2$ \\
H3 affine                & $a_i, s_i$          & \ding{55}\ \ catastrophic (79--138) \\
H4 deep model            & $\delta$ (nonlin.)  & \ding{55}\ \ $\le 0$ \\
\midrule
Oracle affine (skyline)  & $a_i, s_i$ (labels) & \ding{51}\ \ $+3.02$ \\
\bottomrule
\end{tabular}
\end{table}

\begin{table}[t]
\caption{Oracle ceiling decomposition (LOSO, per dimension). The gain is
scale-dominated (offset alone buys only $0.9$).}
\label{tab:oracle}
\begin{tabular}{lccc}
\toprule
Predictor & MAE$_{\text{val}}$ & MAE$_{\text{aro}}$ & Overall \\
\midrule
prior only & 27.26 & 31.22 & 29.24 \\
$+$ oracle per-subject offset & 26.22 & 30.43 & 28.32 \\
$+$ oracle per-subject affine & 23.69 & 28.75 & \textbf{26.22} \\
\bottomrule
\end{tabular}
\end{table}

\subsection{Recoverability does not grow with cohort size}
\begin{figure}[t]
  \centering
  \includegraphics[width=\columnwidth]{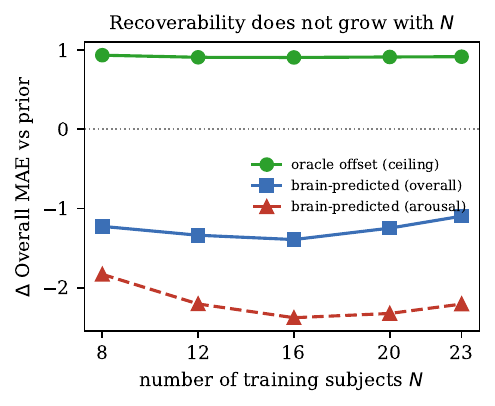}
  \caption{Recoverability learning curve. The oracle gain is flat and positive; the
  brain-predicted gain is flat and negative across $N{=}8\rightarrow23$.
  \emph{Because the prior itself improves with $N$ while recovery does not, the limit
  is on the feature side, not on sample size for estimating the prior.}}
  \label{fig:lc}
\end{figure}

Figure~\ref{fig:lc} plots the brain-predicted offset gain against the number of
training subjects. The oracle gain is $N$-independent ($\approx\!+0.9$); the
brain-predicted gain is negative and flat across $N{=}8\rightarrow23$. Notably, more
subjects \emph{do} help the prior---its Overall MAE falls from $30.4$ ($N{=}8$) to
$29.2$ ($N{=}23$)---so the cohort is large enough to estimate the shared structure;
what does not improve is recovery of the individual term. This dissociation isolates
the bottleneck: not the estimation of $\mu$, but the individual information in the
features. The failure is also not an artifact of averaging: the brain-predicted
calibration improves only $6$ of $24$ held-out subjects (the oracle improves $18$),
with per-subject gains ranging from $-7.0$ to $+0.7$ MAE.

\subsection{Analysis}
\label{sec:analysis}
\begin{figure}[t]
  \centering
  \includegraphics[width=0.78\columnwidth]{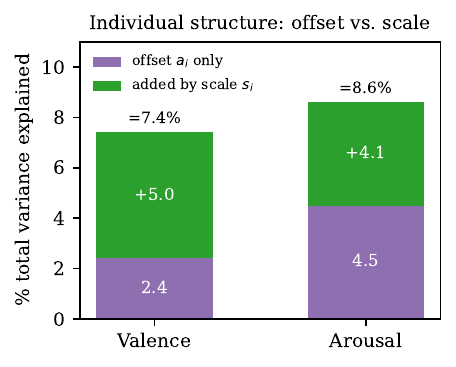}
  \caption{The systematic individual variance is dominated by per-subject
  \emph{scale}, not offset. \emph{This is why affine prediction (H3) is unstable: the
  quantity that matters most enters multiplicatively.}}
  \label{fig:offscale}
\end{figure}

\textbf{Why the oracle gain is scale-, not offset-dominated.}
Figure~\ref{fig:offscale} splits the systematic individual variance into an offset
part and the increment added by allowing a per-subject scale. Scale contributes the
majority (valence: $2.4\%\!\to\!7.4\%$; arousal: $4.5\%\!\to\!8.6\%$): subjects
differ mainly in how strongly they modulate their ratings, not merely in baseline.
This is also why H3 is catastrophic---a scale $\hat{s}_i$ multiplies $\mu$, so error
in an unpredictable quantity is amplified---and why offset-only calibration (H2) has
little to gain even in the oracle.

\textbf{Why arousal is harder than valence.}
The two dimensions differ sharply in Fig.~\ref{fig:var}: valence is $71\%$
stimulus-shared with ISC $0.84$ and only $22\%$ noise, whereas arousal is $46\%$
shared, ISC $0.67$, and $46\%$ noise. Arousal therefore has both a weaker prior
(lower shared variance) and a noisier individual target, so its systematic signal
($8.6\%$) is embedded in twice the noise. Consistent with this, neural offset
prediction is merely unhelpful for valence but \emph{anti-predictive} for arousal:
with so much noise, the cross-subject estimate aligns with the wrong direction.

\textbf{Why the learning curve is flat.}
If cohort size were the bottleneck, adding subjects should raise recoverability
toward the oracle. Instead (Fig.~\ref{fig:lc}) it lifts the \emph{prior} (better
$\mu$ estimate) but leaves recovery flat and negative. The two effects dissociate:
estimating the shared component is data-limited and improves with $N$; recovering
the individual component is \emph{feature}-limited and does not. In this regime the
missing ingredient is individual-discriminative information in the features, not more
examples of the same features.

\section{Discussion}
\textbf{Methodological implication.}
A single aggregate MAE conflates two very different quantities: how well a system
estimates the shared stimulus response, and how well it recovers individual
differences. We recommend that benchmarks in this shared-stimulus setting
\emph{require}, alongside raw MAE, both (i) the population-prior baseline MAE and
(ii) the \emph{recovered fraction} of an oracle individual-calibration bound. This
turns ``the model uses the brain signal'' into a measurable claim and prevents
prior-driven gains from being credited to neural modeling.

\textbf{Reconciling with reported gains.}
If individual differences are hard to recover, why do reported scores on such tasks
keep improving? Our decomposition points to several routes that do \emph{not} require
recovering $\delta$: a better or more stable estimate of the shared prior $\mu$
(which improves with cohort size, \S\ref{sec:results}); improved preprocessing and
denoising; the high variance of evaluation on small subject pools
\cite{varoquaux2018cv}; and residual leakage from the shared-stimulus protocol
itself. A headline improvement in aggregate MAE therefore need not indicate that a
model has learned anything individual---the ambiguity our recovered-fraction metric
is designed to remove. This mirrors findings that strong, simple baselines often
match elaborate models once evaluation is controlled \cite{dacrema2019progress,
sculley2018winners}.

\textbf{General implication.}
As the community scales up architectures---graph networks, transformers, and
increasingly foundation models---our results are a reminder that a task can approach
an information ceiling that added capacity cannot cross. For MER-PS under this
protocol, the evidence is consistent with the shared stimulus response being nearly
exhausted by a simple prior, and the individual remainder being, for now, not
recoverable from the features we extract. We raise this cautiously and as a
hypothesis worth testing on other cohorts, not as a universal claim.

\textbf{Future work.}
Three directions could move past the current ceiling without simply enlarging the
model. \emph{Transductive adaptation} would exploit each test subject's own unlabeled
signal to estimate their scale/offset online. \emph{Few-shot calibration} would use a
handful of labeled seconds per new subject to fit $(a_i,s_i)$ directly---turning the
oracle skyline into an achievable target at a small labeling cost. \emph{Foundation
models} pretrained on large physiological corpora \cite{labram2024} might supply the
individual-discriminative features our hand-crafted set lacks. Each is a concrete way
to test whether the ceiling is intrinsic or an artifact of features and scale.

\section{Limitations and Threats to Validity}
We are explicit about scope. (1) \emph{One dataset}: all results are on a single
EEG--fNIRS corpus; other cohorts may differ. (2) \emph{Shared-stimulus LOSO}: the
prior is strong precisely because train and test reuse identical stimuli; our
conclusions do not transfer to \emph{unseen}-stimulus generalization, where the prior
would not apply. (3) \emph{Affine oracle}: our ceiling assumes a per-subject affine
map; a richer per-subject model would raise the ceiling (strengthening the negative
result) but we do not test it. (4) \emph{Features and capacity}: we study pooled band
features and one architecture family; richer spatio-spectral/connectivity features or
other models could behave differently. (5) \emph{Small $n$}: LOSO error bars are wide
\cite{varoquaux2018cv}, so we rely on monotone/directional effects rather than fine
differences.

\section{Conclusion}
For this EEG--fNIRS continuous-emotion dataset and protocol, the legitimate
population prior appears to function as both a strong baseline and a practical
ceiling. The residual gap
is a small, scale-dominated per-subject calibration that, across a ladder of linear
and deep predictors and across cohort sizes from 8 to 23 subjects, we do not recover
from the neural features we extract; against an oracle its recovered fraction is
essentially zero, and for arousal neural prediction is anti-predictive. Our
experiments suggest that, in this regime, progress is more likely to come from
transductive or few-shot calibration, or richer (possibly pretrained) features, than
from higher-capacity subject-general models---while recognizing that larger cohorts
or unseen-stimulus protocols may tell a different story.

\bibliographystyle{ACM-Reference-Format}
\bibliography{refs}

\end{document}